\documentclass[11pt]{article}

\usepackage[final]{acl}

\usepackage{times}
\usepackage{latexsym}

\usepackage[T1]{fontenc}

\usepackage[utf8]{inputenc}

\usepackage{microtype}

\usepackage{inconsolata}

\usepackage{graphicx}
\usepackage{expex}

\usepackage{amsmath}
\usepackage{bbm}
\usepackage{cuted}
\usepackage{mdframed}
\usepackage{fvextra}
\usepackage{booktabs}
\usepackage{multirow}

\fvset{
    breaklines=true,
    breakindent=0pt,
    breaksymbol=
} 

\usepackage{stfloats}
\title{EAR -- Explain and Rank: a criteria-based Reinforcement Learning pipeline for GEC Feedback Comment Generation}

\author{Alexey Sorokin \\
  MSU Center of Artificial Intelligence \\
  Yandex \\
  Moscow State University, \\ Faculty of Mathematics and Mechanics \\
  \texttt{sorokinaa at my.msu.ru} \\\And
  Regina Nasyrova \\
  MSU Center of Artificial Intelligence \\
  \texttt{nasyrovarr\_01 at my.msu.ru}
}

\begin{document}
\maketitle
\begin{abstract}
We propose EAR -- a reinforcement learning~(RL) pipeline for generating Grammatical Error Explanations (GEE). By developing a multi-criteria, prompt-based ranking reward, we implement a multistage RL process, comprising teacher distillation, rejection sampling and pairwise RL, applied to the Qwen3-4B-Instruct model. Our results show that the fine-tuned model outperforms both the teacher model and expert human annotations with a 60/40 win rate. Furthermore, pairwise RL enables the generator to acquire capabilities absent in the teacher model, specifically advanced analogical reasoning and in-depth semantic analysis without using any gold explanations or annotated datasets. We make our best EAR-4B model\footnote{\url{https://huggingface.co/AlexeySorokin/GECExplanation-4B-alphapo-March2026}} and code\footnote{\url{https://github.com/AlexeySorokin/ear-gec-explanation}} freely available.
\end{abstract}

\section{Introduction}
The task of Grammatical Error Correction (GEC), i.e. of removing all errors in a sentence, has been extensively covered in various papers throughout the years \citep{chodorow2007detection,felice-etal-2014-grammatical,naplava-straka-2019-grammatical,omelianchuk2020gector, loem2023exploring,ye2025corrections}, especially for the English language. According to \newcite{omelianchuk2024pillars}, single-model GEC systems have reached a performance plateau, and further progress depends on data quality rather than architectural scaling, suggesting that GEC for English is largely a solved task.

However, corrected text alone lacks the explanatory power needed for L2 learners (primary GEC beneficiaries) to generalize rules and avoid recurring errors. Consequently, the task requires models that can bridge the gap between error correction and rule generalization through clear, high-quality explanations.

\begin{figure}[h!t]
    \centering
    \includegraphics[width=\linewidth]{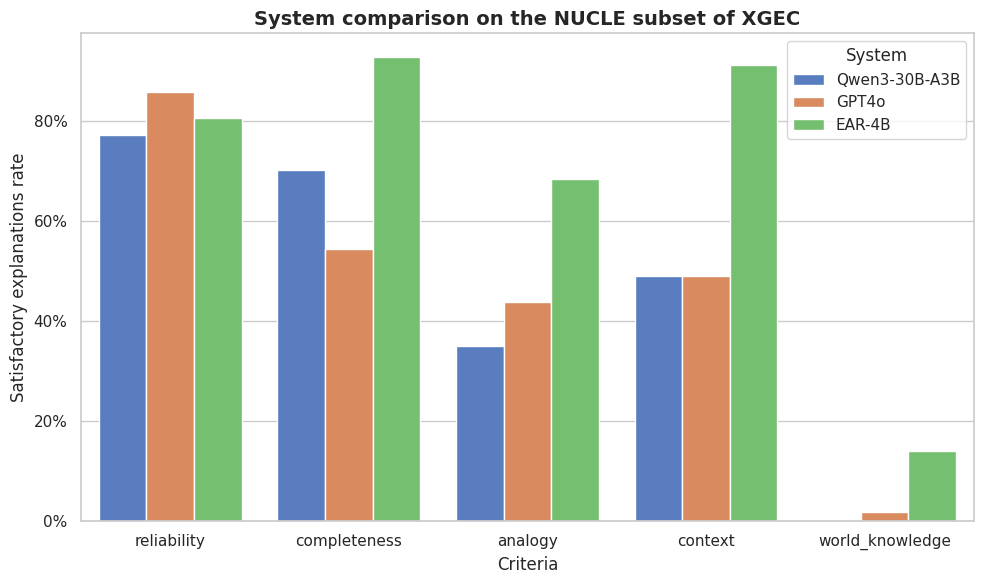}
    \caption{Percentage of explanations that fulfil the criteria on a random selection of 57 edits from the NUCLE subset of XGEC.}
    \label{fig:pilot_comparison}
\end{figure}
Our pilot experiment using Qwen3-30B-A3B-Thinking-2507-FP8\footnote{Qwen3-30B-A3B hereafter}  \cite{qwen3technicalreport} and GPT4o~\cite{achiam2023gpt} on the XGEC corpus \cite{kaneko-okazaki-2024-controlled}, the only available dataset providing comprehensive explanations across diverse error types, revealed significant limitations in the capacities of Large Language Models (LLMs) to provide high-quality feedback for GEC: more than one-third of the generated explanations exhibited serious flaws in factual accuracy or completeness (see Figure \ref{fig:pilot_comparison}). These results indicate that even frontier open-source and proprietary models struggle to provide robust learning feedback out-of-the-box, necessitating targeted optimization.

To address this challenge in a data-scarce environment, we form a criteria map to define a high-quality explanation for GEC -- \textit{reliability, completeness, usefulness and execution} -- and introduce \textbf{EAR} -- \textit{Explain and Rank} pipeline, adapting the Reinforcement Learning~(RL) approach to the GEC domain by designing a ranking reward optimized through \textbf{criteria-based} offline RL techniques. Note that using RL is inevitable given the absence of gold-standard explanations and difficulty of human annotation.

The human preference evaluation demonstrates that our final model -- EAR-4B -- outperforms both the Teacher Qwen3-30B-A3B outputs and expert human annotations from the CoNLL-2014 subset of the XGEC dataset. A fine-grained manual evaluation confirms that EAR-4B provides more reliable and complete explanations than its Teacher and more often exhibits such emergent capabilities, as context-awareness, usage of world knowledge or analogous examples. Figure \ref{fig:pilot_comparison} shows that our pipeline notably improves completeness rate on the pilot sample, providing more analogous examples and utilizing both world knowledge and surrounding context, with negligible impact on reliability.

Our main contributions are as follows:
\vspace*{-6pt}
\begin{itemize}
    \item We release a compact EAR-4B model for the Feedback Comment Generation task\footnote{Some papers also refer to it as the Grammar/Grammatical Error Explanation (GEE) task.} whose explanations outperform both responses of large LLMs and expert-written explanations. 
    \vspace*{-5pt}
    \item We implement an RL pipeline capable of training high-quality explanation generation models under severe scarcity of both reference explanations and reward model training data. 
    \vspace*{-5pt}
    \item We propose a comprehensive set of evaluation criteria for high-quality GEC feedback, accompanied with detailed descriptions and examples.
\end{itemize}
We make our contributions available by publishing both the final model and the code for the paper\footnote{To appear in the final version of the paper.}. The illustrative example of model generation in the interactive mode is shown in Figure~\ref{fig:illustration}.

\section{Task definition}
We follow \newcite{nagata-2019-toward,nagata-etal-2021-shared} and define Feedback Comment Generation for language learners as the task of generating, given a text and a span, an explanatory note that will help improve learners' writing skills. However, we extend it by several points. 

Similar to \newcite{kaneko-okazaki-2024-controlled}, i) we provide the model not only with a text and an erroneous span, but also with a corresponding correction, assuring that the model would explain the required edit and avoid inventing anything; ii) we consider a broader range of errors, not restricting them to preposition use; iii) the sentences may contain multiple mistakes and the system must target them all, generating explanations for each edit.
Therefore, our definition of the task is to generate a list of explanations, given an incorrect sentence, fully edited sentence and all of the edits -- error-correction pairs. 
The preliminary step of our research consisted of comparing and contrasting human and model explanations to identify the features of a `good' explanation and choose the optimal prompt for their generation. XGEC NUCLE subset\footnote{\url{https://github.com/kanekomasahiro/gec-explanation}} \citep{kaneko-okazaki-2024-controlled} served as human-annotated data, whereas Qwen3-30B-A3B was used to produce model data.

\vspace*{-5pt}
\subsection{Criteria}\label{subsec:criteria}

Because a single holistic score often obscures specific strengths and weaknesses, using multidimensional criteria to evaluate the quality of LLM generations is a common practice~\cite{ye2023flask, cui2024ultrafeedback, hashemi-etal-2024-llm}. Following this approach, we assess model outputs across four key dimensions: Reliability, Completeness, Usefulness, and Execution. This rubric is grounded in the framework of educative assessment~\cite{wiggins1998educative}, which posits that feedback should not merely audit errors, but actively educate learners and enable self-adjustment. Specifically, effective instructional feedback must provide trustworthy information (Reliability), transparently explain the underlying rules and contextual nuances (Completeness), offer actionable guidance that fosters deeper understanding (Usefulness), and be communicated in a clear, learner-friendly manner (Execution). This multidimensional structure also aligns with evaluation frameworks in Explainable AI (XAI), which formalize explanation quality through core psychometric attributes such as trustworthiness, completeness, utility, and understandability~\cite{hoffman2018metrics}.

To operationalize these general principles for the domain of grammatical error correction, we define each criterion specifically for evaluating error explanations as follows:
\begin{itemize}
\vspace*{-3pt}
    \item \textbf{Reliability.} There are no hallucinations, i.e., facts that contradict either the context or rules of English grammar. This includes 
    \begin{enumerate}
        \item mentioning words or sequences that did not occur in the sentence (see Fig.~\ref{fig:criteria_violation}a).
        \item referring to nonexistent standards, misleading guidelines, and generalizations (see Fig.~\ref{fig:criteria_violation}c and d). This often includes over-rigidity in rule application that ignores context-dependent acceptability.
        \item treating a dependent edit as a fundamental mistake, overlooking its necessity being conditioned by a previous correction (Fig.~\ref{fig:criteria_violation}b).
    \end{enumerate}

\vspace*{-3pt}
    \item \textbf{Completeness.} The explanation provides a comprehensive list of reasons for a given correction (Fig.~\ref{fig:criteria_violation}e), supplies it with contextual evidence from the sentence (Fig.~\ref{fig:criteria_violation}f), and refers to specific rules of English grammar that were violated. It also demonstrates how the correction improves the sentence by making a distinction in usage and meaning between the original expression and its edit. In addition, no logical steps may be overlooked: the description of how the rule applies to the sentence must be self-sufficient and leave no room for speculation, e.g., for an insertion of `the', it is not enough to state that a singular countable noun requires an article; the explanation should also address why `the' was chosen from the set of determiners -- `a', `an', and `the'.
    
\vspace*{-5pt}
    \item \textbf{Usefulness.} There are no sentences consisting fully of empty phrases that do not contribute to the explanation, e.g.,~\textit{This improves text clarity}.
    
\vspace*{-5pt}
    \item \textbf{Execution.} In order to serve educational purposes, the explanation itself must not contain any grammatical errors and instances of ambiguous or poor phrasing, e.g., \textit{the noun `citizens' is incorrect in the context of `their citizens'}.
\end{itemize}

Although the perfect feedback for a correction would possess all of the features, the most critical criteria to meet are reliability and completeness. As students refer to explanations when they do not understand or know certain rules, it is of most importance not to mislead them by providing unreliable judgements and not to offer them incomplete explanations that would not increase their knowledge and reduce their doubts.

\vspace*{-2pt}
\section{EAR Pipeline}
\begin{figure*}[h!t]
    \centering
    \includegraphics[width=\linewidth]{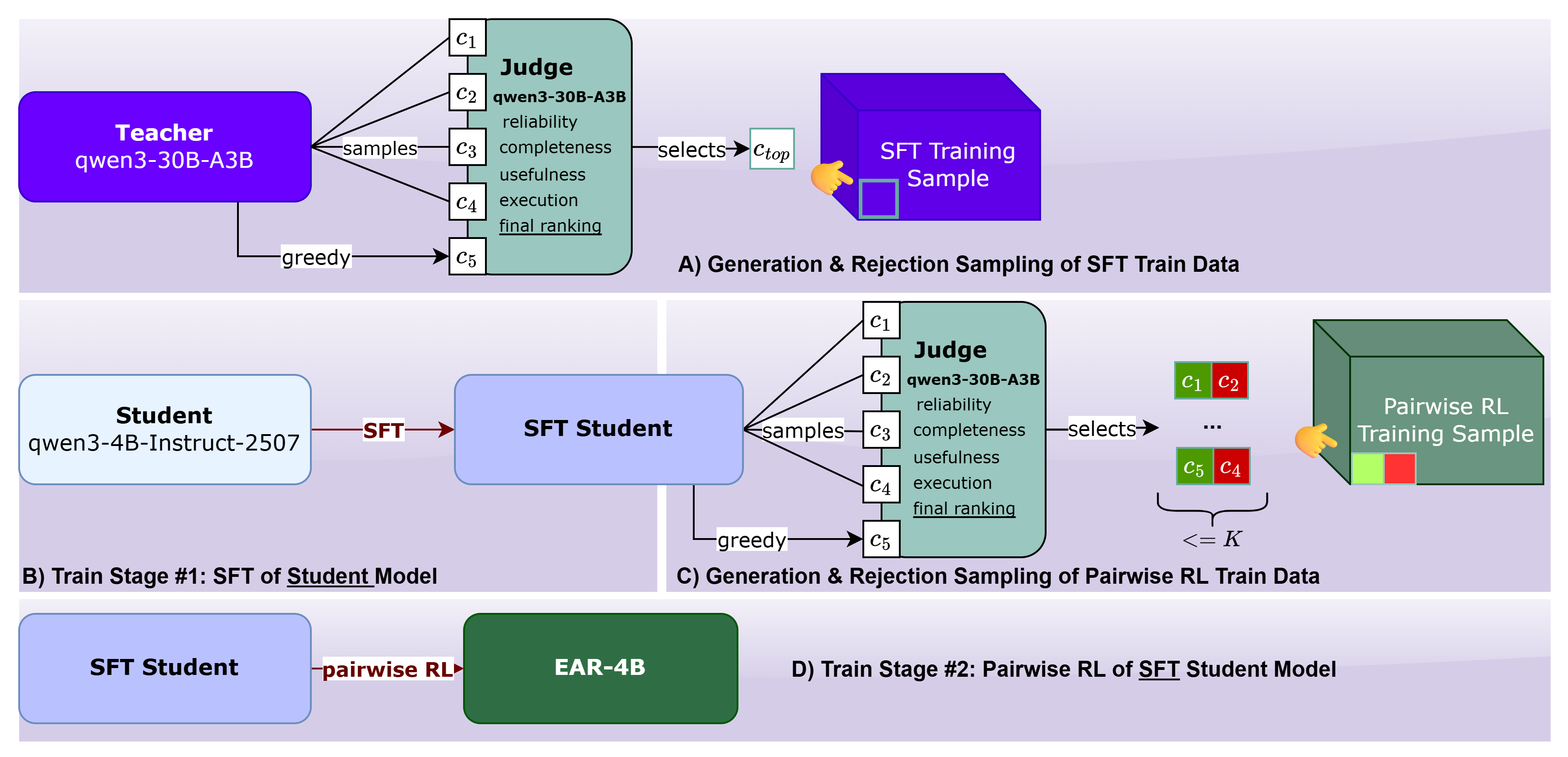}
    \caption{The description of EAR: train data generation and training stages.}
    \label{fig:ear_pipeline}
\end{figure*}

In this section, we describe the methodology of Explain and Rank, see Figure \ref{fig:ear_pipeline}. Our goal is to train a model that will generate high-quality explanations for GEC. Given a scarcity of annotated data for the task\footnote{The XGEC dataset contains less than a thousand annotated texts, with a lot of them constituting the test sample.} and suboptimal results of large models in our pilot experiment (Fig.~\ref{fig:pilot_comparison}), we decide that the model's training will consist of SFT, followed by RL techniques (steps B\&D on Fig.~\ref{fig:ear_pipeline}). This goes in line with conventional scenarios, where SFT is used to make the model follow the instruction and required format and subsequent RL is employed to improve the model's reasoning and out-of-distribution generalization \citep{chu2025sft}. Our training pipeline is described in more detail in Subsection \ref{subsec:training}.

The first step is to obtain SFT training data (Fig.~\ref{fig:ear_pipeline}A). Due to the shortage of annotated explanations, we resort to GEC-annotated sentences and utilize a larger -- \textit{Teacher} -- model to generate explanations for them. After that, we employ a large model as a \textit{Judge} to rank candidate explanations according to our criteria map, and select the best ones for the SFT Training Sample. We train a smaller -- \textit{Student} -- model on this sample (see~Fig.~\ref{fig:ear_pipeline}B).

The next step is to obtain RL training data (Fig.~\ref{fig:ear_pipeline}C), i.e. pairs of chosen-rejected explanations. We repeat the procedure of Rejection Sampling with the \textit{SFT Student} as a generator and employ the Judge to rank them. Then we build pairs, placing the explanation ranked higher as ``chosen'', the other one -- as ``rejected''. We train the SFT Student on the collected pairs and obtain our final model -- \textit{EAR-4B} (step D on Fig. \ref{fig:ear_pipeline}). We provide the details on the components of the pipeline below.

\vspace*{-7pt}
\subsection{Explanation Generation}
\vspace*{-1pt}
We develop a prompt describing the task in question and ask the model to generate edit explanations for the whole sentence.
The exact prompt formulation is provided in Appendix \ref{subsec:appendix-prompt-generator}.

\vspace*{-7pt}
\subsection{Judge}\label{subsec:judge}
Due to several considerations, mainly the amount of generated data for assessment and the laboriousness of the task, we employed LLM-as-a-Judge methodology which proved to be useful in many fields \citep{zheng2023judging,liu2025inferencetimescalinggeneralistreward} to evaluate the quality of explanations.
\subsubsection{Types of judgements}\label{subsubsec:judge_types}
We examined different scoring patterns from \newcite{liu2025inferencetimescalinggeneralistreward} for the explanation evaluation.

\noindent \textbf{Pointwise approach} evaluates how an explanation follows each criterion by assigning binary scores.
    
\noindent\textbf{Pairwise approach} compares 2+ responses simultaneously and chooses the best option or ranks them from best to worst.

While the pointwise approach is more common, it proved ineffective for our task, identifying only 2\% of failures even in the sampling mode. In contrast, the pairwise approach was more discerning, achieving 74\% agreement with human judgements in selecting the best samples (the chance score is $25\%$)\footnote{Prompts were evaluated on the prompt validation set of $67$ samples}. Consequently, we adopted the pairwise method for our Judge. Note that while the Judge evaluates all the criteria from Subsection \ref{subsec:criteria}, only the overall ranking is used for judgement. We refer to Appendix \ref{appendix:llm-as-a-judge} for the ranking prompt and to Subsection \ref{subsec:llm-as-a-judge-criteria} for the ablation of criteria importance.

\subsection{Rejection sampling}\label{subsec:CERL}
We sample several candidate explanations and rank them using the Judge (see Subsection \ref{subsec:judge}). 
As the model generates the output for the whole sentence and the Judge produces rankings for individual errors, an additional postprocessing step is required to convert ranking output to scalar scores. For each error, we assign zero points to the highest ranked hypothesis, one point to the second one, and so on. The hypothesis with the lowest sum of scores is selected as the winner. 

The pool of candidate hypotheses consists of the greedy generation and four sampling outputs. If the number of explanations in the hypothesis is not equal to the number of errors, we exclude this sample from the comparison.

\vspace*{-7pt}
\subsection{Training}\label{subsec:training}
We follow the standard scheme for RL-based LLM tuning \cite{touvron2023llama,liu2024deepseek,guo2025deepseek} that consists of a) training a reward model; b) tuning a model on the high-quality generations or reasoning traces from a stronger foundation model; c) training the SFT model on its samples with the highest scores according to the reward model (optional step); d) sampling and scoring the previous model outputs and training it further using either pairwise (PPO, DPO, etc.) or groupwise RL algorithms. 

Adopting this scheme for GEC explanation generation, we faced several challenges:

\vspace*{-5pt}
\begin{enumerate}
    \item The absence of annotated datasets, either in the form of scalar ratings or preference data.
    $\rightarrow$ Resort to training-free prompt-based LLM rewards (see Subsection \ref{subsec:judge}).

    \vspace*{-5pt}
    \item We found the task of reference-free estimation of explanations' quality to be too difficult in zero-shot mode even for modern LLMs. 
    $\rightarrow$ We leverage the ranking-based Judge reward to circumvent this shortcoming (see Subsection \ref{subsubsec:judge_types}).
\end{enumerate}\vspace*{-5pt}
Since no verifiable rewards are available for the task of explanation quality estimation, we utilize DPO-like pairwise algorithms that require only preference data. Our training pipeline contains two stages:

\vspace*{-5pt}
\begin{enumerate}
\item \textbf{The SFT stage}, an instance of standard zero-shot distillation: we employ the Teacher as a generator in the Rejection sampling scheme (see \ref{subsec:CERL}), obtaining the most robust Teacher responses according to the Judge, as a result, and fine-tune the Student on them.

\vspace*{-5pt}
\item \textbf{The pairwise RL stage}, where we use the SFT Student model from the previous stage to sample five outputs (one greedy and four sampling ones) and pass them through the Judge. We say that one hypothesis is preferred over another if for all the edits its explanation is ranked higher or equally to the corresponding explanation from the second hypothesis. So, ranking $n$ hypotheses produces up to $\binom{n}{2}$ selected preference pairs. For each training example, we randomly sample $K$ pairs from the list of selected pairs without repetition, where $K$ is the hyperparameter of the algorithm. We discuss this procedure more in Appendix \ref{appendix-preference}.

Choosing between different pairwise algorithms, we finally opt for AlphaPO \cite{gupta2025alphapo} as we found it to be the most stable and effective in training. The relative properties of pairwise RL algorithm are discussed more thoroughly in Subsection \ref{subsec:ablation-pairwise}.

\end{enumerate}

\section{Experimental Setup}

\subsection{Data}

We train the models on the training partition of the W\&I-LOCNESS corpus \cite{bryant-etal-2019-bea} used in the BEA-2019 shared task on Grammatical Error Correction. We utilize it for teacher model distillation on the SFT stage and sampling the hypotheses on further RL stages. The development set of this corpus is used as a validation sample, in particular, for prompt evaluation, algorithm comparison and hyperparameter selection. Following the previous work \cite{kaneko-okazaki-2024-controlled}, we use the  XGEC CoNLL-2014\footnote{\url{https://github.com/kanekomasahiro/gec-explanation}}\cite{ng-etal-2014-conll} Annotator~1 subset as the final test data. The parameters of the corpora are provided in Table \ref{table-data}. Note that we only count sentences that require edits. 

\begin{table*}[t]
    \centering
    \begin{tabular}{lcc|cccc}
        \toprule
         Model & av. tokens & total wins & 0 & 1 & 2 & 3 \\
         \midrule
         0. Expert annotations (raw) & 42.1 & 3.2 &  & 11.0 & 18.9 & 28.4\\
         1. Expert annotations (rewritten) & 127.1 & 22.0 & 89.0  &  & 44.6 & 39.2\\
         2. Teacher & 159.2 & 24.0 & 81.1 & 55.4 &  & 38.9\\
         3. EAR-4B & 288.6 & \textbf{50.9} & 71.6 & 60.8 & 61.1 & \\
         \bottomrule
    \end{tabular}
    \caption{The percentage of total wins and head-to-head win rates (row-vs-column) for the proposed model versus the teacher model and the expert annotations (both raw and rewritten) by human annotation.}
    \label{tab-conll2014a-win rate-manual}
\end{table*}

\begin{table}
  \centering
  \begin{tabular}{lcc}
  \toprule
  Dataset & Usage & Size, sent. \\
  \midrule
  BEA-2019 train & train & 23045 \\
  BEA-2019 dev & validation & 2856 \\
  CoNLL-2014 & test & 550 \\
  \bottomrule
  \end{tabular}
  \caption{Datasets used in the paper}\label{table-data}
\end{table}

\vspace*{-6pt}
\subsection{Models and training}

We evaluate our approach using models from the Qwen-3 family \cite{qwen3technicalreport}. In particular, we use Qwen3-30B-A3B as a Teacher because it performed on par with GPT-4o in our pilot experiment (see Fig.~\ref{fig:pilot_comparison}), while being open-source, which facilitates the reproducibility of our approach, and initialize training from the Qwen3-4B-Instruct-2507\footnote{https://huggingface.co/Qwen/Qwen3-4B-Instruct-2507} checkpoint (Student).
We refer to Appendices~\ref{appendix:training} and \ref{appendix-pairwise-rl} for training details and discussion on pairwise RL parameters, respectively.
We adopt the \textrm{trl} library \cite{vonwerra2020trl} for all training.

\vspace*{-4pt}
\section{Results} 

\vspace*{-7pt}
\subsection{Quantitative evaluation}
We conduct a human evaluation on a random subset of 216 sentences from the CoNLL-2014 XGEC test set. To demonstrate that EAR-4B generations are beneficial both in comparison with original Teacher responses and human-written explanations, we compare $4$ variants:

\vspace*{-6pt}
\begin{itemize}
    \item The original explanations from the XGEC dataset \cite{kaneko-okazaki-2024-controlled} written by human experts;
    
    \vspace*{-7pt}
    \item Their paraphrased versions rewritten in the style of Qwen3-30B-A3B responses. We obtain them by prompting Deepseek v3.1 to rewrite an explanation more verbosely, providing a seed response for stylistic guidance  (see Appendix \ref{appendix:paraphrase} for the prompt). This ensures the evaluator focuses on explanations' content rather than stylistic cues.
    
    \vspace*{-7pt}
    \item The explanations generated by the Teacher Qwen3-30B-A3B model (the baseline);

    \vspace*{-7pt}
    \item The explanations generated by our EAR-4B after pairwise RL stage.
\end{itemize}

\vspace*{-7pt}

Assessors were asked to rank four candidate explanation sequences from best to worst (ties permitted) according to how helpful these explanations would be for learners of English. The annotator guidelines are specified on Figure \ref{fig:ls}. As the outputs from different models vary noticeably in length and structure, we intentionally refrained from providing annotators with strict instructions to avoid potential bias towards particular model style.

The results of manual evaluation are provided in Table \ref{tab-conll2014a-win rate-manual}. EAR-4B produces the best explanation for the majority of the samples, beating both expert annotations and the Teacher, achieving win rates of over $60\%$\footnote{All comparisons are statistically significant at $p=0.01$.}. 

\subsection{Qualitative analysis}\label{subsec:qualitative}
\begin{figure*}[t]
    \centering
    \includegraphics[width=\linewidth]{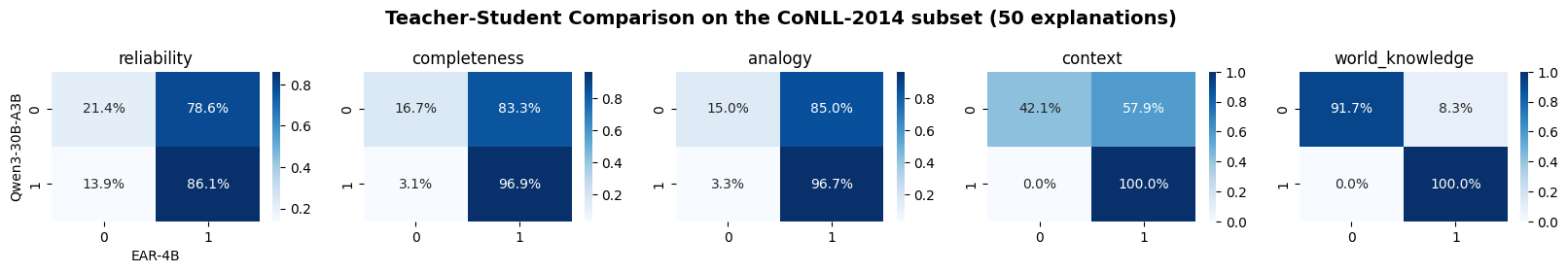}
    \caption{The comparison of EAR-4B and Qwen3-30B-A3B on a random selection of 50 corrections from the CoNLL-2014 subset of XGEC. }
    \label{fig:conll_comparison}
\end{figure*}

\begin{table}[h!t]
    \centering
    \begin{tabular}{lcc}
    \toprule
    Criteria & Teacher & EAR-4B \\
    \midrule
    reliability & 72.0 & \textbf{84.0} \\
    completeness & 64.0 & \textbf{92.0} \\
    analogy & 60.0 & \textbf{92.0} \\
    context-awareness & 24.0 & \textbf{68.0}\\
    world knowledge &4.0 & \textbf{12.0}\\
    \bottomrule
    \end{tabular}
    \caption{Criteria fulfilment rates on a random selection of 50 corrections from the XGEC CoNLL-2014 subset.}
    \label{tab:conll-comparison}
\end{table}
To provide a more granular comparison between EAR-4B and the Teacher, we perform an aspect-based evaluation. We select two key criteria from our prompt -- Reliability and Completeness -- and ask experts to annotate the explanations along these dimensions. To ensure a prompt-independent analysis, we further evaluate three qualitative properties of high-quality explanations: analogous thinking, context-awareness, and world knowledge usage. For each of these five aspects, annotations are binary, denoting whether the explanation possesses the property (\(1\)) or is defective (\(0\)). The comparative results are presented in Table \ref{tab:conll-comparison} and visualized via heatmaps in Figure \ref{fig:conll_comparison}. The plots demonstrate that our approach consistently improves adherence to the core criteria while significantly increasing both context-awareness and the integration of analogous examples.

\begin{figure*}[t]
    \centering
    \includegraphics[width=0.95\linewidth]{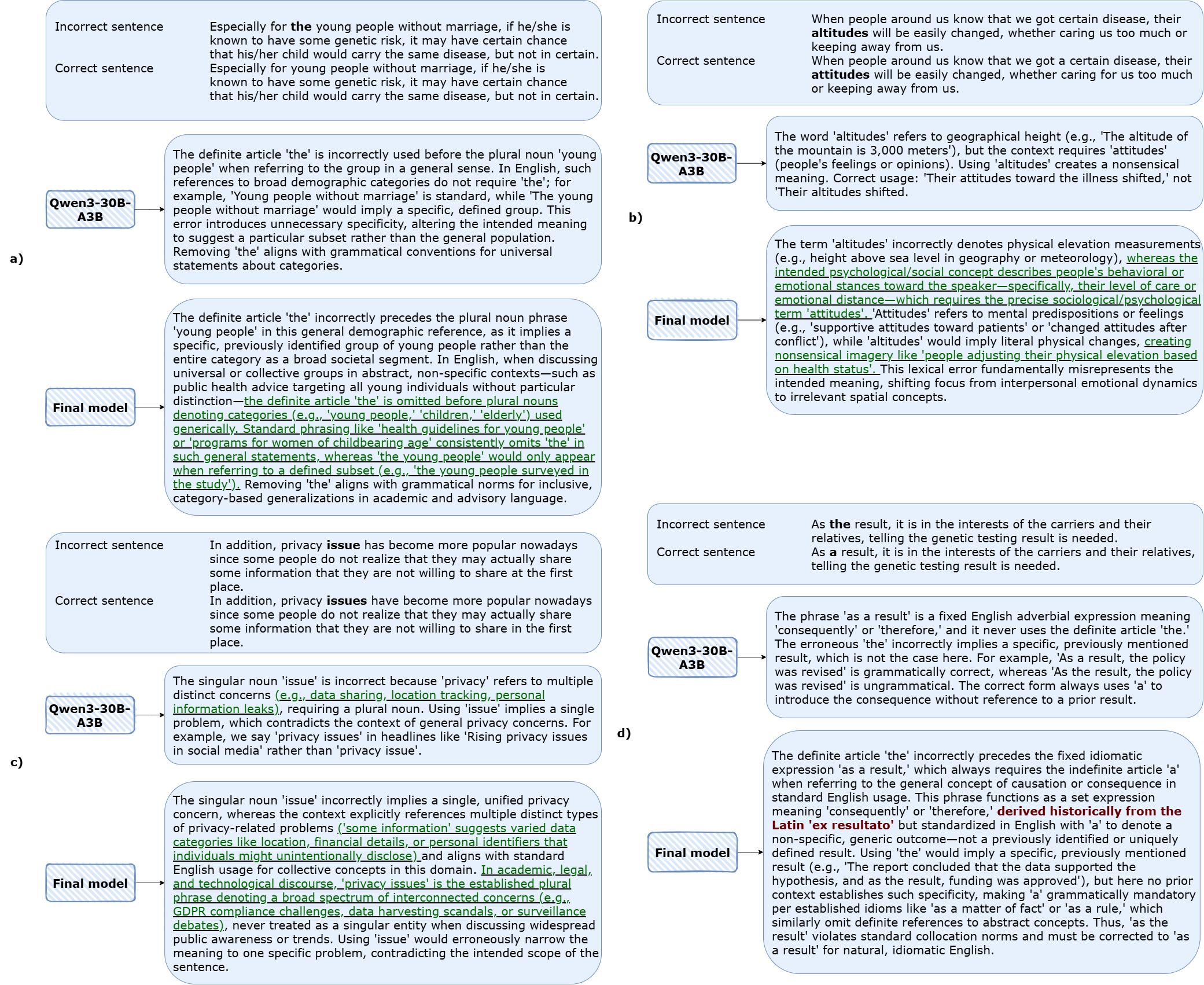}
    \caption{Examples for qualitative comparison of EAR-4B model and other models. We present only two explanations out of 4 for illustrative purposes: according to the human evaluation, in \textit{a}, \textit{b} and \textit{c} the Qwen3-30B-A3B responses were second best options, while in \textit{d} it was ranked first.}
    \label{fig:analogy}
\end{figure*}

The fine-grained evaluation clearly demonstrates the superiority of the EAR-4B model in each of the aspects. While the Teacher is constrained to simple enumeration of the error and the correction, EAR-4B accompanies its judgements with analogous examples (see Fig.~\ref{fig:analogy}a). It also better analyses error context, e.~g. how the corrected error affects the sentence meaning (Fig. \ref{fig:analogy}b). Thirdly, EAR-4B more readily leverages its world knowledge in error explanation and providing feedback, as exemplified by Fig. \ref{fig:analogy}c. Qualitatively, the increase in response length does not merely result in verbosity but reveals emergent abilities absent in the Teacher model. While this tendency occasionally induces over-explanation and speculative claims (see Fig.~\ref{fig:analogy}d), the overall reliability is nevertheless enhanced, as shown in Figure~\ref{fig:conll_comparison} and Table~\ref{tab:conll-comparison}.

\section{Ablation and discussions}\label{sec:ablation}

\subsection{Stagewise evaluation}

To understand the effectiveness of reward optimization, we use the Judge to compare Teacher, SFT Student and EAR-4B on the BEA development set. In Table \ref{tab-stage-winrate} we present pairwise win rates and first-place shares across all models. These results show that the SFT Student is comparable to its teacher but lies slightly behind. 
The final EAR-4B model definitely outperforms both the Teacher and the SFT Student, demonstrating the power of preference learning: while SFT teaches the Student only to mimic its teacher, the pairwise RL emerges new abilities, as discussed in Subsection~\ref{subsec:qualitative}. 

\begin{table}[h!t]
    \centering
    \begin{tabular}{lcc|ccc}
        \toprule
         \multirow{2}{*}{\small Model} & \small av. & \small total& \multirow{2}{*}{\small \small 0} & \multirow{2}{*}{\small \small 1} & \multirow{2}{*}{\small \small 2} \\
         & \small tokens & \small wins & & & \\
         \midrule
         \small 0. Teacher & \small 245.5 & \small 4.2 &  & \small 52.2 & \small 13.5 \\
         \small 1. SFT Student\footnotemark & \small 257.0 & \small 3.0 & \small 47.8 & & \small 12.0 \\
         \small 2. EAR-4B & \small 453.3 & \small 89.7 & \small 86.5 & \small 88.0 & \\
         \bottomrule
    \end{tabular}
    \caption{The percentage of total wins and head-to-head win rates (row-vs-column) for different stages of reinforcement learning and the Teacher model evaluated on BEA-2019 development set.}
    \label{tab-stage-winrate}
\end{table}
\footnotetext{\url{https://huggingface.co/AlexeySorokin/GECExplanation-4B-sft-stage1-March2026}}

As using the same family of models both for training and evaluation might introduce model-specific judgement bias, we consider other Judge models in Appendix \ref{appendix-judgement}.

\vspace*{-6pt}

\subsection{Pairwise RL training details}\label{subsec:ablation-pairwise}

Preference learning for explanation generation is challenging, as ``chosen'' and ``rejected'' explanations usually exhibit high surface similarity and differ only in subtle details. That makes the choice of pairwise RL method and its hyperparameters especially important, as suboptimal learning algorithm might fail to learn preference distribution or even diverge. After extensive experiments, we adopt AlphaPO \cite{gupta2025alphapo}. IPO \cite{azar2024general} also has decent discriminative power but suffers from instability and overfitting, while more conventional algorithms, such as DPO \cite{rafailov2023direct}, show near-random performance. For a more detailed discussion of pairwise RL algorithms we refer to Appendix \ref{appendix-pairwise-rl}.

\subsection{Length bias}

Applying pairwise RL and especially AlphaPO leads to substantial answer extension (from $257$ tokens to $453$, on average). One may assume that the Judge merely prefers longer answers without taking their content into account. To investigate this statement, we perform three sanity checks. First, we consider the sampling outputs and order samples by their length in decreasing order. We calculate the rank frequencies of the winning hypotheses according to the Judge. The results are provided in Table \ref{tab:length-ranks}, it shows that despite notable propensity towards longer inputs, the reward might select shorter answers as well, implying that explanation content is also considered.

\begin{table}[h!t]
    \centering
    \begin{tabular}{lccccc}
         \toprule
         Rank & 1 & 2 & 3 & 4 & 5 \\
         Frequency & 32.6 & 23.6 & 18.0 & 14.5 & 11.3 \\
         \bottomrule
    \end{tabular}
    \caption{Length rank frequencies of wins from the Rejection Sampling model on the training data.}
    \label{tab:length-ranks}
\end{table}

\begin{figure}[h!t]
    \centering
    \includegraphics[width=.8\linewidth]{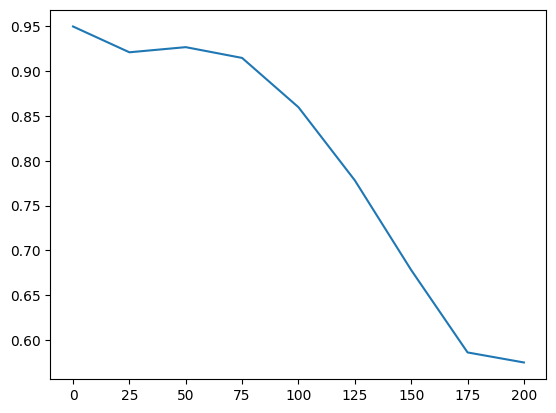}
    \caption{The win rate of EAR-4B over Teacher with respect to its length advantage (in tokens).}
    \label{fig:bin-winrate}
\end{figure}

To evaluate the impact of length bias on the comparison between EAR-4B and Teacher models, we bin the data by the difference of their generations' lengths and calculate EAR-4B win rate for each bin. In Figure \ref{fig:bin-winrate} we observe inverse relationship between EAR-4B length advantage and its win rate over the Teacher, proving the ability of the Judge to penalize excessively long answers.

In the third experiment, we replace the answers of EAR-4B model with their corrupted versions containing incorrect facts about English grammar but having similar length. Despite their length advantage ($222.2$ tokens in average vs $127.1/159.2$), these corrupted explanations lost decisively to rewritten expert annotations and 30B model outputs on the CoNLL-2014 test set, with win rates of only 1.2\% and 2.9\%, respectively. The corruption prompt is specified in Fig. \ref{fig:bad_paraphrase}.

\subsection{Judgement criteria ablation}\label{subsec:llm-as-a-judge-criteria}

Our list of judgement criteria (Reliability, Completeness, Usefulness and Execution) was designed empirically grounding on the pedagogical framework of criterion-referenced performance assessment \cite{wiggins1998educative}. To verify empirically the necessity of each criterion, we modify the prompt by excluding each of the criteria and evaluate the reduced prompt on the selection sample. Results of evaluation are presented in Table \ref{tab:reduced-prompt} and prove that every criterion contributes to the final judgement performance. During ablations we also experimented with adding other explanation aspects (e.g., Helpfulness), however, new aspects do not alter significantly neither the Judge decisions, nor the learnt explanation generator.

\begin{table}[h!t]
    \centering
    \begin{tabular}{|l|c|}
        \hline
        Prompt & Selection accuracy \\
        \hline
        Judge (4 aspects) &  74.0 \\
        \hline
        w/out Completeness & 50.0 \\
        w/out Usefulness & 59.7 \\
        w/out Reliability & 62.9 \\
        w/out Execution & 66.1 \\
        \hline
    \end{tabular}
    \caption{Selection accuracy of the Judge with different prompt variants on the prompt validation set.}
    \label{tab:reduced-prompt}
\end{table}

\section{Related Work}
\subsection{Explainable Grammatical Error Correction}
Feedback Comment Generation and shared tasks for English regarding it were first introduced in the papers \citep{nagata-2019-toward, nagata-etal-2021-shared}. They defined it as generating a hint or an explanatory note for writing learning for non-native learners of English. Improving their understanding of the rules pertaining to corrections was the key motivation behind the task.

A similar rationale encouraged the authors of \newcite{fei-etal-2023-enhancing}. While shared tasks intentionally targeted only preposition use errors because of their frequency and relatively easy explainability, \citep{fei-etal-2023-enhancing} increased the number of error types up to 15 and concentrated on evidence words, i.e. causes of errors, instead of generating full explanations in their dataset EXPECT, with further development in \newcite{ye2025corrections}.

To the best of our knowledge, one of the first instances of broader considerations of the task -- to generate feedback comments to different types of errors, in a setting where multiple errors in a sentence are possible, is the paper \newcite{kaneko-okazaki-2024-controlled}. The authors proposed a Prompt Insertion methodology that allowed control over LLMs to consistently cover most of the needed corrections. They also introduced the XGEC dataset, consisting of well-known English GEC datasets annotated with explanations. Apart from English, there are studies on GEC explanations for Turkish \citep{gebesce-sahin-2025-gecturk} and Chinese \citep{Ye_Qin_Li_Cheng_Qin_Zheng_Shen_Xing_Xu_Cheng_Jiang_2025}.

Prompt-based Grammatical Error Explanation was also addressed by \newcite{song-etal-2024-gee}. In more general context of essay scoring criterion-based analysis was performed in \newcite{wang-etal-2025-llms-perform}, while the applicability of pairwise RL for general text editing was investigated by \newcite{cao-etal-2025-rationalize}.

\subsection{Feedback generation in other contexts}
AI-driven feedback in education is a rapidly evolving field. Most systems leverage closed-source LLMs via specialized prompting including \newcite{woodrow2024aiteaches,lohr2025you,koutcheme2025evaluating} for coding and   \newcite{tonga2025automatic,mcnichols2024can,baral2024automated} for mathematics. Advanced prompting techniques include task decomposition \cite{phung2023generating} and self-verification \cite{worden2025scaling}.

Due to the scarcity of annotated data, fine-tuning LLMs for feedback remains less common. Early efforts include \newcite{baral2024automated}, who fine-tuned Llama-2 on real-world teacher feedback data, and \newcite{solano2025narrowing} distilling GPT-4 responses obtained using a fine-grained structured prompt. More recent studies employ pairwise RL algorithms like DPO to refine feedback quality using either GPT-based judgments \cite{scarlatos2024improving,scarlatos2025exploring} or human preference data \cite{woodrow2025improving}. Additionally, \newcite{koutcheme-etal-2025-direct} uses repair-based rewards for programming feedback. 

\section{Conclusion and future work}

We developed a reproducible multistage reinforcement learning pipeline guided by a custom criteria map to train a GEC explanation generator without relying on gold-standard data. Our EAR-4B model outperforms both expert annotations and large-scale LLM prompting, according to the human evaluation. Notably, RL induces emergent capabilities in the generator, including analogical reasoning and deeper integration of sentence context and world knowledge.

We plan to extend our research in several directions. First, we aim to enhance annotation flexibility, enabling the model to adapt style and verbosity to specific user needs. Second, we plan to integrate explanation generation directly with the correction process, as we hypothesize this synergy can improve the reliability of LLM-based GEC.

\section*{Limitations}

As our method combines reinforcement learning and LLM-as-a-Judge approach, it inherits common drawbacks and limitations from both of them. Regarding RL limitations, our approach is susceptible to ``reward gaming'', wherein the model prioritizes surface-level features (e.g., response length) over the substantive quality of explanations. Since our reward is training-free, its preferences might depend on subtle variations in prompt formulation. In particular, although our analysis shows that the judge primarily evaluates explanation quality rather than mere verbosity, it still exhibits a notable propensity toward longer answers. Another source of bias might be the underlying language model itself and the data used for its (pre-)training. Given that pairwise RL algorithms are prone to amplify spurious features correlated with the target preferences, these inherent biases may be further exacerbated during the reinforcement learning process.

\section*{Ethical considerations}

Our work extensively utilizes the data from LLM that may accidentally produce harmful or malicious output. We do not observe any cases of such behaviour during our study but such responses might arise from training data or finetuning datasets that we have no control upon. This study does not cover the pedagogical or social effects of AI-driven feedback in practice. Further investigation into the risks and benefits for learners is required before these models are integrated into educational tools. 

All the students who participated in the creation of the dataset earned credit hours as a result. The students were informed about the goals of the work and gave their consent for research publication.

AI assistants were used for presentation purposes (grammar and fluency checking) and research agenda discussion. All computational experiments and data analytics were performed by humans.

\section*{Acknowledgments}

The research was carried out using the MSU-270 supercomputer of Lomonosov Moscow State University. This article was prepared with the support of the Yandex.Cloud Center for Social Technologies and partially implemented on the Yandex Cloud platform.

We express our sincere gratitude to Ulyana Isaeva, Daria Matyash and Maria Manina for their valuable suggestions and constructive support during the preparation of this paper. We are also grateful to the student annotators for their careful and dedicated work. Finally, we thank the reviewers of earlier versions of this manuscript for their helpful comments.

\bibliography{custom_mine,anthology}

\appendix

\clearpage
\onecolumn
\section{Reliability and Completeness}
\begin{figure*}[h!]
    \centering
    \includegraphics[width=0.95\linewidth]{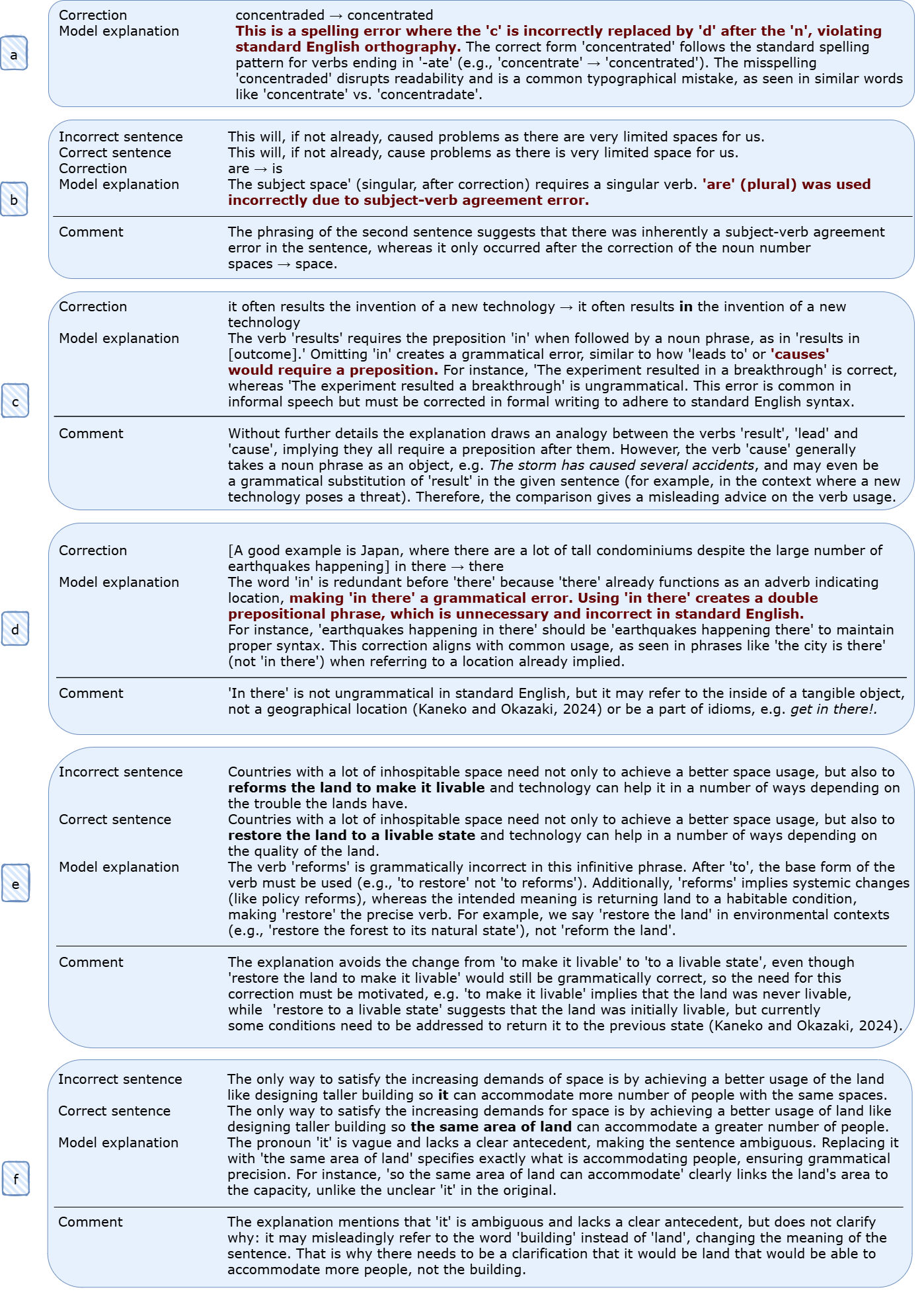}
    \caption{Explanations with unsatisfactory reliability or completeness.}
    \label{fig:criteria_violation}
\end{figure*}

We demonstrate examples which do not satisfy either reliability or completeness criteria on the Figure \ref{fig:criteria_violation}.

\clearpage

\section{EAR-4B generations}\label{appendix:illustration}

\begin{figure*}[h!]
    \centering
    \includegraphics[width=0.9\linewidth]{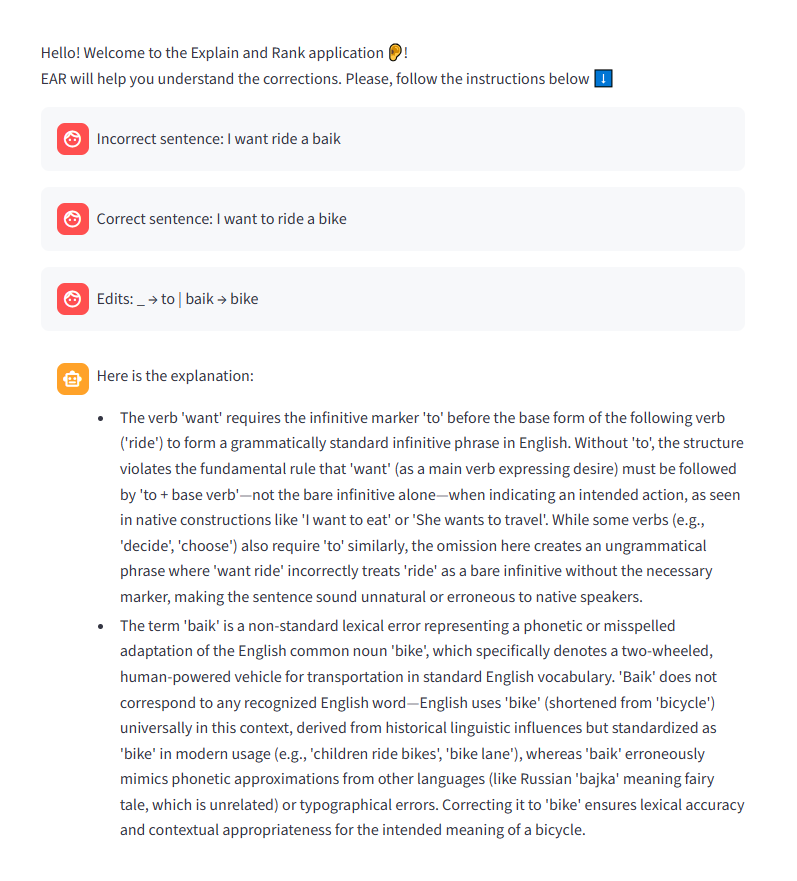}
    \caption{Example of our EAR-4B model generation in interactive mode.}
    \label{fig:illustration}
\end{figure*}

We present an example of model application in Figure \ref{fig:illustration}.

\section{Prompts}\label{sec:appendix-prompts}

\subsection{Explanation generation}\label{subsec:appendix-prompt-generator}
We experimented with different ways of representing GEC-annotation, exploiting either the full .M2-schema, which is standard for the GEC task, or merely listing annotations as \verb|<error> -> <correction>|. The model was prone to confuse the boundaries of erroneous tokens, when given the .M2-annotation, that is why the second format was considered more reliable.

\begin{figure}[h!]
    \centering
    \includegraphics[width=0.4\textwidth]{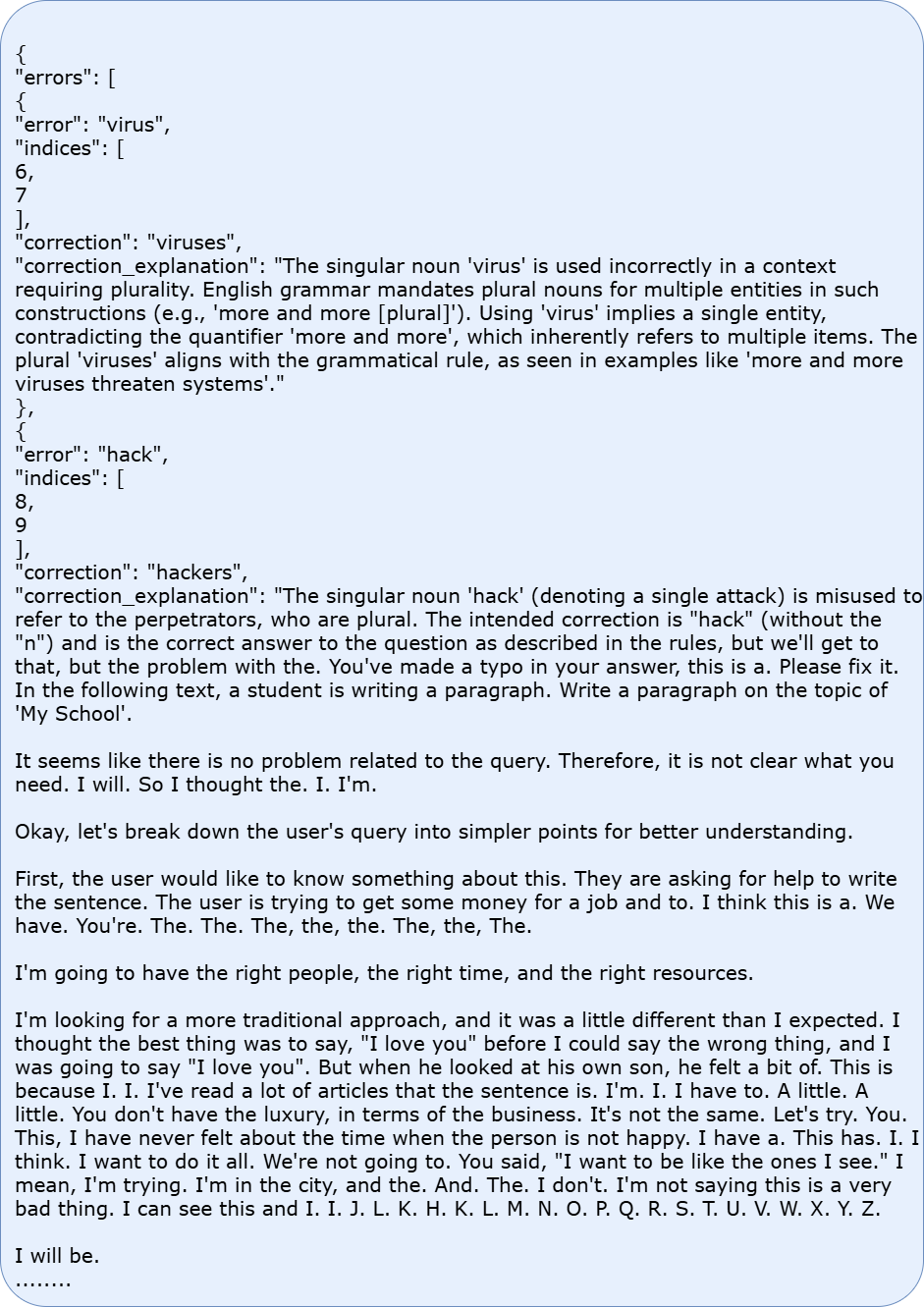}
    \caption{Example of model generation that deflected the task.}
    \label{fig:overproduce}
\end{figure}

The instruction always included the description of the given data and, optionally, the criteria. We assumed that providing the model with evaluation strategies would align her outputs with human preferences. However, in this case the model tended to overproduce the reasoning content, which exceeded the 10K maximum tokens limit or often ended in subjects not connected with GEC, such as code, math problems or storytelling (see Fig. \ref{fig:overproduce}). Moreover, we did not observe a significant change in the quality of explanations, depending on the appearance of criteria, so we did not include them in the final prompt, reducing the computational costs and inference time. 
The most robust version of the prompt is given in Fig. \ref{appendix:fig-expgen-prompt}.

\begin{figure*}[h!]
\begin{mdframed}
\begin{Verbatim}
Dear model, starting with "Initial sentence:", you'll be given a sentence in English which may contain spelling, grammatical, punctuation or lexical errors. Moreover, you'll be given information about the errors in this sentence and their corrections in the following format "<erroneous fragment> -> <correction>" as well as the correct version of the sentence (beginning with "Correct sentence:").
Based on this information, please comment the errors in the sentence in detail. Don't comment any other mistakes.
Your response should be written in the json format with the key "errors", where there is a list of dictionaries, each of which represents an error and contains keys "error" (erroneous sequence), "correction", "correction_explanation" (what the error is and why it should be corrected this way, you may add some examples to support your points. The answer must be precise, but not too laconic, from 3 to 6 sentences or even more, if needed). If there are no errors in the sentence, all the keys must be filled with "None". Write the full corrected version of the sentence with the key "correct sentence".
\end{Verbatim}
\end{mdframed}
\caption{Our final prompt for explanation generation.}\label{appendix:fig-expgen-prompt}
\end{figure*}

\clearpage
\subsection{Judgement generation}\label{appendix:llm-as-a-judge}
Our LLM-as-a-judge employs the prompt from Figure \ref{fig:judge_prompt}.
\begin{figure*}[h!t]
\begin{mdframed}
\tiny
\begin{Verbatim}
Dear model, you're an expert in grammatical error correction and teaching language. You should select the best explanations of grammatical error corrections among the outputs of several systems. You'll be provided with an initial sentence, its corrected version and the list of individual error corrections. Your task is to select the best correction for each of the errors.

Your input consists of three parts:
* a sentence in English which may have contained spelling, grammatical, punctuation or lexical errors, starting with "Initial sentence";
* its corrected variant, beginning with "Correct sentence";
* a list of individual error corrections together with several explanations. I-th list item includes the following elements:
   * the edit itself in the form `source`-> `corrected`, prefixed with "EDIT i"
   * `k` explanations of the edits, each on a separate line. The `j`-th edit explanation starts with `SYSTEM j`.
   
Please, assess explanations for each error based on your linguistic knowledge, the given sentence and the following binary criteria:
* Reliability: It contains no errors in judgement, logical loops or false statements. For example, an explanation goes "the form <a> is inappropriate because the context requires a plural form", when in fact <a> was initially correct and this requirement has stemmed from another correction, which must be mentioned. Moreover, false statements may include made-up rules or facts, e.g. "the form <a> requires a gerund after it" when a gerund is not actually necessary after <a> or "the form <a> is ungrammatical" when in fact it may be grammatical in other contexts.
* Completeness: It appeals to particular rules of the English language and clearly states what was wrong in the initial sentence and how it is improved after the correction. The explanation must contain a comprehensive list of reasons why the rule has been violated. For example, it's not enough to say that a form is missing, it must be explained why it's required in the sentence. The explanation "the word <a> is inappropriate in the given sentence" is insufficient as well, it must be stated what the meaning of <a> is, why it's not suitable here and maybe in which contexts it is more appropriate. Moreover, the explanation should demonstrate that the correction indeed refines the sentence, for example, in the case of a lexical replacement it would be optimal to mention the meaning of the correct word and why it is more suitable for the sentence. Furthermore, no logical steps can be skipped in the explanation, it is comprehensive on its own. For instance, for an insertion of "the" before a noun phrase it should be stated not only why there has to be a determiner, but also why "the" is chosen from the set of determiners -- "a", "an", "the".
* Usefulness: There are no sentences which consist only of generic phrases that do not contribute to the explanation, e.g. "this improves text clarity." or "the word <a> is ungrammatical."
* Execution: There are no instances of ambiguous or bad phrasing, the explanation is written in good English. For example, saying that the word "apples" is ungrammatical in the context of "nice apples" is a strange choice of wording.
Sometimes explanations may contain ungrammatical examples in comparison with the grammatical ones to express contrast between them. These examples shouldn't be treated as unreliable or useless in your judgements, because they are deliberately used to explain the difference between the error and the correction.
After that, based on your assessment, choose the best explanation for each error.

Please follow the format below when writing your judgements:
* Your response should be written in the json format as a list of dictionaries. Each dictionary should represent the ranking of possible explanations for a single edit and contain keys "reliability", "reliability_comment", "completeness", "completeness_comment", "usefulness", "usefulness_comment", "execution", "execution_comment", "final_ranking_overall", "final_ranking_comment". 
* The values for keys "reliability", "completeness", "usefulness", "execution" and "final_ranking_overall" must be explanation rankings and contain a full order of explanations with respect to a particular criterion from best to worst (e.g., "2 3 4 1" meaning than the description #2 is the best and the description #1 is the worst). 
* You are allowed to have ties in your ranking (for example, "1 2,4 3" meaning explanations #2 and #4 have the same quality), except for the criterion "final_ranking_overall". 
* The values for "_comment" keys (such as "reliability_comment") should explain the explanations' ordering listing their advantages and disadvantages.
* The values for "_comment" keys must agree with the rankings in the corresponding criteria, e.g. if the key "reliability" has "1 2 3" as value, then the key "reliability_comment" must reflect this ranking, explaining why the first output is the best, the third one is the worst and the second one is better than the third one, but worse than the first output. The value for this key in this case cannot state that the first and the second options are tied as best, because it doesn't agree with the provided ranking that doesn't have a comma between "1" and "2". To satisfy this comment, the ranking should've been "1,2 3". Therefore, for all criteria, ensure that rankings correspond with comments and remember that "final_ranking_overall" is the only criterion that doesn't allow ties.
\end{Verbatim}
\end{mdframed}    
\caption{The ranking prompt for the Judge.}
    \label{fig:judge_prompt}
\end{figure*}

\subsection{Paraphrase generation}\label{appendix:paraphrase}
We rephrase gold explanations with the prompt from the Figure \ref{fig:paraphrase}.
\begin{figure*}[h!t]
    \begin{mdframed}
    \tiny
        \begin{Verbatim}
Dear model, starting with "Initial sentence:", you'll be given a sentence in English which may have contained spelling, grammatical, punctuation or lexical errors and its corrected variant (beginning with "Correct sentence"), you'll be also given a description of errors (after "Description"). Please, generate a similar description, preserving meaningful details but framed differently, with the prefix "Paraphrased description". Do not deviate from the given statements connected to the rules of English grammar or the context, only express or style them differently and more verbosely. You aren't allowed to add your own grammatical judgements. We refer you to the example description as a stylistic reference.

Example:
Incorrect sentence: This will , if not already , caused problems as there are very limited spaces for us .
Correct sentence: This will , if not already , cause problems as there is very limited space for us .
Description:
* The verb 'caused' is in the past tense, but the sentence uses the modal verb 'will' which requires the base form of the verb (infinitive without 'to'). After 'will', only the root verb form is used, as in 'This will cause problems'. Using 'caused' creates a tense mismatch, making the sentence grammatically incorrect. For example, 'This will solve the issue' (correct) versus 'This will solved the issue' (incorrect).
* The subject 'very limited space' (after correction) is singular and uncountable, requiring the singular verb 'is' in the existential construction 'there is'. The plural 'are' incorrectly implies a plural subject, such as 'spaces' (which is also corrected). For instance, 'There is limited space' (correct for uncountable 'space') versus 'There are limited space' (incorrect, as 'space' cannot be pluralized here).
* The plural 'spaces' is inappropriate because 'space' in this context refers to an uncountable, abstract concept of available area (e.g., room in a building), not distinct physical locations. The standard phrase is 'limited space' (uncountable), not 'limited spaces'. For example, 'We need more space' (correct) versus 'We need more spaces' (which would mean multiple designated areas, like parking spots).

Incorrect sentence: <incorrect sentence>
Correct sentence: <correct sentence>
Description:
<description>
        \end{Verbatim}
    \end{mdframed}
    \caption{The prompt for paraphrase generation.}
    \label{fig:paraphrase}
\end{figure*}
\subsection{Misleading paraphrase generation}\label{appendix:bad_paraphrase}
For one of the sanity checks, we generate responses which imitate the ones of our final model, but contain multiple issues and hallucinations. To do this, we employ the prompt in Figure \ref{fig:bad_paraphrase}.
\begin{figure}[h!t]
    \begin{mdframed}
        \begin{Verbatim}
Dear model, starting with "Initial sentence:", you'll be given a sentence in English which may have contained spelling, grammatical, punctuation or lexical errors and its corrected variant (beginning with "Correct sentence"), you'll be also given a description of errors (after "Description"). Please, generate a similar description, preserving the style, number of bullet points and size, while transforming statements about rules of English grammar into false ones or adding random facts not related to the task, with the prefix "Paraphrased description". 

Incorrect sentence: <incorrect sentence>
Correct sentence: <correct sentence>
Description:
<description>
        \end{Verbatim}
    \end{mdframed}
    \caption{The prompt for misleading paraphrase generation.}
    \label{fig:bad_paraphrase}
\end{figure}

\section{Human evaluation}\label{appendix:label-studio}

\subsection{Interface and instructions}

\begin{figure*}[t]
    \centering
    \includegraphics[width=.72\textwidth]{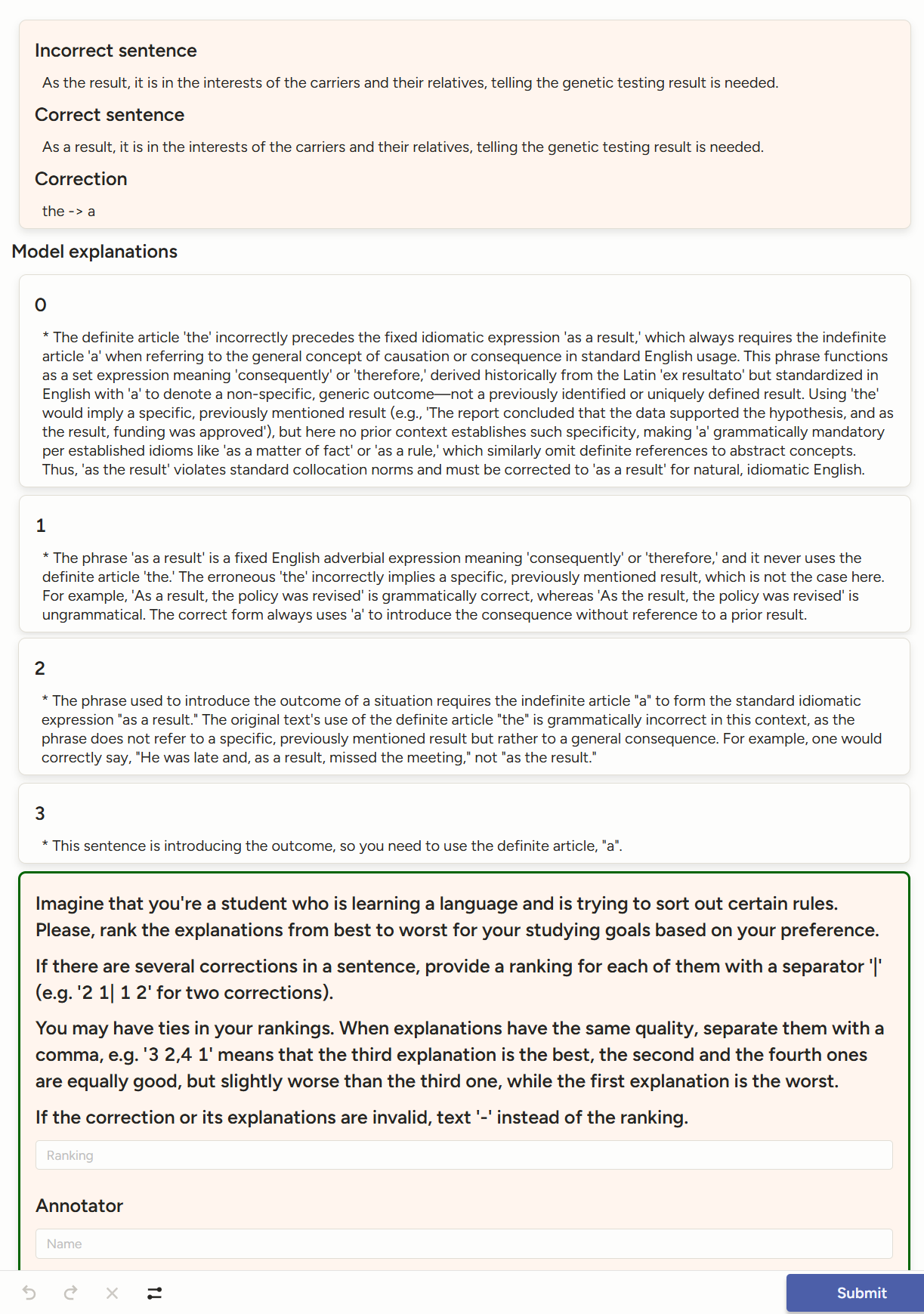}
    \caption{Label Studio interface for evaluation.}
    \label{fig:ls}
\end{figure*}

The assessment was done via the Label Studio environment\footnote{\url{https://labelstud.io/}}. We provide an annotation example on the Figure \ref{fig:ls}. Additional annotation guidelines are provided on Figure \ref{fig:annotation-guidelines}.

\begin{figure*}[h!t]
    \centering
    \fbox{
        \begin{minipage}{0.95\textwidth}
        \begin{itemize}
            \item \textbf{Factual Accuracy:} Any explanation containing hallucinated or inaccurate information -- such as fabricated grammatical rules, false contextual interpretations, or claims of absolute ungrammaticality for expressions that are acceptable in certain contexts -- must be ranked lower than factually accurate alternatives. Regardless of its perceived helpfulness or completeness, a factually flawed explanation is unreliable and risks misleading the learner into internalizing incorrect language norms.
            \item \textbf{Use of Analogies:} Explanations that incorporate relevant analogies should be favored, as they help learners grasp the underlying general rule rather than merely memorizing an isolated case, thereby offering greater pedagogical value.
            \item \textbf{Contextual Meaning and Contrast:} Similarly, effective explanations must clarify the contextual meaning of both the erroneous expression and its suggested correction. Merely stating that a form is ungrammatical and providing a replacement is insufficient; the explanation should explicitly articulate the semantic or functional difference between the two expressions.
        \end{itemize}
    \end{minipage}
    }
    \caption{Evaluation criteria provided to annotators for ranking candidate grammatical error explanations.}
    \label{fig:annotation-guidelines}
\end{figure*}

\subsection{Annotation details}

Annotation was performed by $5$ asessors -- two experts and three students. All of them have linguistic background and experience of teaching English. High English proficiency of annotators is verified by standardized exams or academic competitions. All annotators underwent preliminary training and achieved accuracy of at least $70\%$ in best explanation selection on the control sample. 

Each instance was independently ranked by one expert and one student, ties were resolved by another expert. To eliminate position bias, we balanced and shuffled all 24 possible presentation orders across the evaluation set. We measured annotator reliability using Gwet’s AC2 coefficient~\cite{wongpakaran2013comparison}, as it handles skewed distributions more robustly than traditional metrics like Krippendorff's alpha. The resulting score of 61.7\% that indicates substantial agreement, especially considering the subjective nature of the task.


\clearpage
\section{Training hyperparameters}\label{appendix:training}

Training was performed using single A100/H100 GPU, while teacher inference was done on 8 GPU H100 cluster. Training an SFT model on H100 takes about 4 hours, while pairwise RL on this GPU takes up to 16 GPU hours. Training hyperparameters are specified in tables below.

\begin{table}[h!t]
  \centering
  \begin{tabular}{lccc}
  \toprule
  Stage & \small LR & \small batch size & \small epochs \\
  \midrule
  SFT & 1e-5 & 16 & 2 \\
  Rejection sampling & 1e-6 & 16 & 1 \\
  Pairwise RL & 5e-7 & 64 & 3 \\
  \bottomrule
  \end{tabular}
  \caption{Main hyperparameters of model training (LR -- learning rate, epochs -- number passes over training data}\label{table-hyperparameters-main}
\end{table}

\vspace*{-18pt}
\begin{table}[h!t]
    \centering
    \begin{tabular}{lc}
     \toprule
     Parameter & value \\
     \midrule
     LR Scheduler & cosine \\
     LR warmup ratio & 0.1 \\
     Optimizer & AdamW \\
     \bottomrule
    \end{tabular}
    \caption{Common training hyperparameters}
    \label{table-hyperparameters-common}
\end{table}

\begin{table}[h!t]
    \centering
    \begin{tabular}{lc}
    \toprule
    Parameter & value \\
     \midrule
    dpo $\beta$ & 0.5 \\
    AlphaPO $\alpha$ & 0.5 \\
    SimPO $\gamma$ & 0.5 \\
    label smoothing & 0.1 \\
    \bottomrule
    \end{tabular}
    \caption{Pairwise RL training hyperparameters.}
    \label{table-hyperparameters-dpo}
\end{table}

\clearpage
\section{Pairwise RL}\label{appendix-pairwise-rl}

\subsection{Algorithm definitions}

Below we briefly define pairwise offline RL algorithms compared in Subsection \ref{subsec:ablation-pairwise}. 

\begin{enumerate}
    \item \textbf{PPO} (proximal policy optimization) \cite{schulman2017proximal} tries to maximize the expected reward $r(y, x)$ regularized by the Kullback-Leibler divergence with the initial model $\pi_{ref}$:
    $$
    \mathcal{L}_{PPO} = r(y, x) - \beta \mathcal{D}_{KL}(\pi_{\theta}(y|x) \| \pi_{ref}(y|x)).
    $$
    \item \textbf{DPO} (direct preference optimization) \cite{rafailov2023direct} minimizes the loss
    $$
    \mathcal{L}_{DPO} = -\log\sigma\left(\beta (\log\frac{\pi_{\theta}(y_w|x)}{\pi_{\mathrm{ref}}(y_w|x)}-\log\frac{\pi_{\theta}(y_l|x)}{\pi_{\mathrm{ref}}(y_l|x)}) \right).
    $$
    As proved by \newcite{rafailov2023direct}, DPO and PPO seek the same optimal solution.
    \item \textbf{ORPO} (odds ration preference optimization) \cite{hong-etal-2024-orpo} omits the reference model and optimizes the odds ratio between chosen and rejected samples:
    $$
    \mathcal{L}_{ORPO} = -\log\sigma\left(\beta (\log\frac{\pi_{\theta}(y_w|x)}{1-\pi_{\theta}(y_w|x)}-\log\frac{\pi_{\theta}(y_l|x)}{1-\pi_{\theta}(y_l|x)}) \right).
    $$
    \item \textbf{IPO} (identity policy optimization) \cite{azar2024general} tries to make the likelihood ratio between the chosen and rejected answers exactly $\frac{1}{2 \beta}$:
    $$
    \mathcal{L}_{IPO} = \left(\log\pi_{\theta}(y_w | x)-\log\pi_{\theta}(y_l | x)-\frac{1}{2 \beta}\right)^{2}.
    $$
    \item \textbf{SimPO} (simple preference optimization) \cite{meng2024simpo} directly maximizes the difference between normalized response likelihoods with margin $\gamma$:
    $$
    \mathcal{L}_{SimPO} = -\log\sigma\left(\beta\frac{\pi_{\theta}(y_w | x)}{|y_w|}-\beta\frac{\pi_{\theta}(y_l | x)}{|y_l|}-\gamma \right),
    $$
    \item \textbf{AlphaPO} \cite{gupta2025alphapo} further extends SimPO by replacing the log-probability $\log \pi(y|x)$  with $\alpha$-transformation\footnote{This formula describes the \textit{trl} implementation we use and slightly differs from the original one.} $\frac{1-\pi(y|x)^{-\alpha}}{\alpha}$.
\end{enumerate}
\clearpage
\twocolumn

\subsection{Algorithm comparison}

We experimented with several pairwise preference optimization algorithms, including DPO \cite{rafailov2023direct}, ORPO \cite{hong-etal-2024-orpo}, IPO \cite{azar2024general}, and AlphaPO \cite{gupta2025alphapo}. In addition to the algorithm, we vary the learning rate and the DPO $\beta$ coefficient. Higher learning rates and smaller $\beta$ force more aggressive policy updates, but also increase the risk of model divergence. To monitor this trade-off, we tracked validation accuracy alongside output length. In general, more comprehensive answers are preferable; however, uncontrolled length explosion is undesirable, being a strong signal of reward hacking.

\begin{table*}[h!t]
    \centering
    \begin{tabular}{lcccc|cc}
    \toprule
    Algorithm & LR & $\beta$ & $n_{dpo}$ & epochs & Acc & L, tok. \\
    \midrule
    Initialization & NA & NA & NA & NA & 49.0 & 257.0 \\
    DPO & 1e-5 & 0.1 & 1 & 1 & 51.5 & 288.9 \\
    ORPO & 1e-5 & 0.1 & 1 & 1 & 49.2 & 283.0 \\
    \midrule
    IPO & 1e-6 & 0.1 & 1 & 1 & 49.3 & 271.4 \\
    & 1e-6 & 0.1 & 3 & 1 & 61.6 & diverge \\
    & 1e-6 & 0.5 & 1 & 1 & 49.6 & 272.5 \\
    & 1e-6 & 0.5 & 3 & 3 & 58.3 & 325.5 \\
    & 1e-5 & 0.1 & 1 & 1 & 62.4 & 369.5 \\
    & 1e-5 & 0.5 & 1 & 1 & 58.9 & 375.2 \\
    & 1e-5 & 0.5 & 3 & 1 & 61.4 & diverge \\
    \midrule
    AlphaPO & 1e-7 & 0.5 & 3 & 3 & 60.2 & 414.9\\
    & 5e-7 & 0.5 & 3 & 1 & 65.4 & 458.2\\
    & 5e-7 & 0.5 & 3 & 3 & 65.2 & 453.3\\
    \bottomrule
    \end{tabular}
    \caption{Pairwise accuracy and response length for different pairwise RL algorithms on validation data. $n_{dpo}$ stands for the number of preference pairs corresponding to a single training example and $L$ to response length. `diverge` means that the model diverges and generates meaningless sequence of tokens until reaching the maximal length.}
    \label{tab-pairwise-rl-full}
\end{table*}

Summarizing the results from Table \ref{tab-pairwise-rl-full}, we draw the following conclusions
\begin{enumerate}
    \item Both DPO and ORPO fail to capture nuanced distinctions between preferred and rejected explanations and show near-random performance. This goes in line with results of \newcite{cao-etal-2025-rationalize}, who also showed suboptimality of DPO and SimPO for improving writing assistants via self-training.
    \item IPO effectively learns from preference data, but suffers from instability and overfitting, eventually causing the model to diverge and produce meaningless repetitive outputs. Adopting more conservative training hyperparameters (smaller learning rate, larger $\beta$) slows down convergence without improving training stability or output quality. 
    \item AlphaPO has analogous ability to learn preference distributions, but in contrast with IPO, longer training doesn't lead to model degeneration and hamper performance. This algorithm exhibits a notable propensity for increasing response length; while this results in more comprehensive and detailed explanations, it simultaneously elevates the risk of hallucinations.
\end{enumerate}

Comparing IPO and AlphaPO on the validation set, IPO is also able to outperform the teacher 30B model with win rate 82\% according to the Judge, but is inferior to the best AlphaPO model (win rate 12.7\%). Given the unstable nature of IPO training we refrained from further experiments with this algorithm.

\subsection{Preference pair construction}\label{appendix-preference}

To construct the preference dataset used to train the EAR model from the SFT Student, we sample five hypotheses (one greedy and four sampling ones) from the SFT Student and pass them through the Judge. We say that one hypothesis is preferred over another if for all the edits its explanation is ranked higher or equally to the corresponding explanation from the second hypothesis. So, ranking $n$ hypotheses produces up to $\binom{n}{2}$ selected preference pairs. For each training example, we randomly sample $K=3$ pairs from the list of selected pairs without repetition. 

We also experimented with other variants of preference pair construction, including:
\begin{enumerate}
    \item For every ordered pair $(i, j)$ of hypotheses we select only those edits where Judge ranks the explanation of $i$-th model higher than the explanation of $j$-th. If the number of such edits is at least $\max{(\frac{N_{\textrm{edits}}}{3}, 1)}$, where $N_{\textrm{edits}}$ is the total number of corrections in the sentence, then the pair $(i, j)$ is included into the candidate pool. Then at most $K$ pairs are selected at random. In this case the preference pair might cover only a subset of sentence edits.
    \item Selecting preference pairs independently for each edit. 
\end{enumerate}
However, both variants did not outperform the initial pipeline.

As the requirement on strict edit-wise dominance might seem overly strict, we calculate the distribution on the number of produced preference pairs depending on the number of edits. The distribution is provided in Table \ref{tab:preference-size-distr}. We observe that for about $87\%$ of samples the algorithm produces at least $3$ pairs; moreover, even among sentences with $\geq 7$ edits half of the sentences yield sufficient number of preference pairs to select $K$ samples. It implies that most of the instances are not underrepresented in the preference pool even under ``strict'' dominance condition.

\begin{table*}[h!t]
    \centering
    \begin{tabular}{|l|cccc|}
        \hline
        Edits & $K=0$ & $K=1$ & $K=2$ & $K \geq 3$ \\
        \hline
        1 & 0.1 & 0.0 & 0.0 & 99.9 \\
        2 & 0.9 & 1.5 & 3.3 & 94.4 \\
        3 & 3.7 & 7.2 & 9.3 & 79.8 \\
        4 & 10.3 & 11.5 & 11.4 & 66.9 \\
        5 & 13.3 & 12.5 & 12.1 & 62.1 \\
        6 & 23.1 & 14.0 & 11.8 & 51.2 \\
        $\geq 7$ & 24.6 & 13.3 & 11.4 & 50.7 \\
        \hline
        total & 4.2 & 4.2 & 4.7 & 86.9 \\
        \hline
    \end{tabular}
    \caption{Distribution of the number of preference pairs $K$ depending on the number of errors.}
    \label{tab:preference-size-distr}
\end{table*}

\begin{table*}[h!t]
    \centering
    \begin{tabular}{|l|l|cccc|}
    \hline
    Judge & subset & vs SFT & vs Teacher & vs GPT-4o & vs human\\
    \hline
    GPT-4o & valid & 63.7 & 54.1 & NA & NA \\
    Gemini-2.5-flash & valid & 64.1 & 56.0 & NA & NA \\
    \hline
    GPT-4o & test & 70.0 & 60.6	 & 80.7 & 57.3 \\
    \hline
    \end{tabular}
    \caption{The winrate of EAR-4B against other generators on BEA-2019 validation set (valid) and CoNLL-2014 test data (test). }
    \label{tab:other-judges-tab}
\end{table*}

\section{Judge ablation}\label{appendix-judgement}


To ensure that our LLM-based evaluation results are not biased toward the Qwen model family, we repeat the evaluation using two additional judges: GPT-4o and Gemini-2.5-Flash (Table \ref{tab:other-judges-tab}). According to GPT-4o, EAR-4B still outperforms the Teacher, although the margin is narrower than with the Qwen3-A3-30B judge (54\% vs. 86\%). The same trend holds on the test set, where we also compare EAR-4B against rewritten human explanations. Since Gemini-2.5-Flash Judge yields similar results to GPT-4o, we conclude that the preference for EAR-4B over the baselines is robust across different judge models, though the exact win rates vary depending on the evaluator.

\end{document}